\documentclass[11pt,nocontents]{roboparty-report}

\usepackage{bm}

\newtheorem{theorem}{Theorem}
\newtheorem{corollary}{Corollary}
\newtheorem{proposition}{Proposition}

\input{roboras-titlepage}
\reporttitle{RoboRAS: A Unified Calibration and Domain\texorpdfstring{\\}{ }Randomization System for Zero-Shot Sim-to-Real}
\reportshorttitle{ROBORAS}
\reportsubtitle{}
\newcommand{\equalmark}{\texorpdfstring{\textsuperscript{*}}{}}
\newcommand{\corrmark}{\texorpdfstring{\textsuperscript{\textdagger}}{}}
\reportauthors{Zengxiang Huang\equalmark,
  Zhexiong Wang\equalmark, Zhengyi Fang,
  Yuchen Bian, Hanbing Zhang, Qimai Yan,
  Guangxin Yang, Junhan Sun, Shengze Xu,
  Jianjie Chen, Haoyang Luo, Qihang Chen,
  Rui Song, Mingzhe Liu, Haifeng Zhang\corrmark,
  Qiaozhi Wang\corrmark}
\reportaffiliations{\textsuperscript{*}Equal contribution\quad
  \textsuperscript{\textdagger}Corresponding author}
\reportcontact{Qiaozhi Wang (\href{mailto:wangqiaozhi@roboparty.com}{wangqiaozhi@roboparty.com}),
  Haifeng Zhang (\href{mailto:hayfung@tongji.edu.cn}{hayfung@tongji.edu.cn})}
\reportprojecturl{}
\reportgithub{https://github.com/Roboparty/RoboRAS}
\reportkeywords{}

\reportlogo{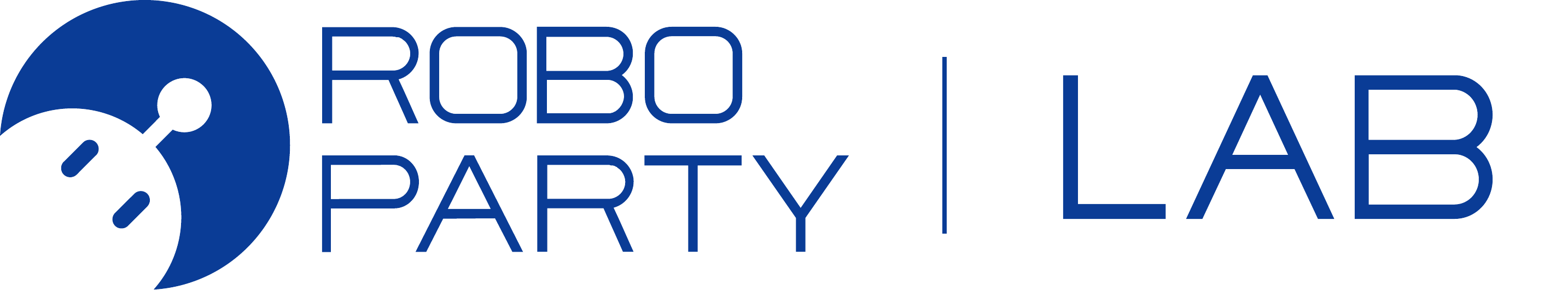}
\reportwordmark{assets/brand/roboparty-lab.pdf}
\reportheadertext{ROBOPARTY LAB}

\begin{document}
\makereporttitle
\noindent\begin{minipage}{\linewidth}
\captionsetup{type=figure}
\centering
\includegraphics[width=0.95\linewidth]{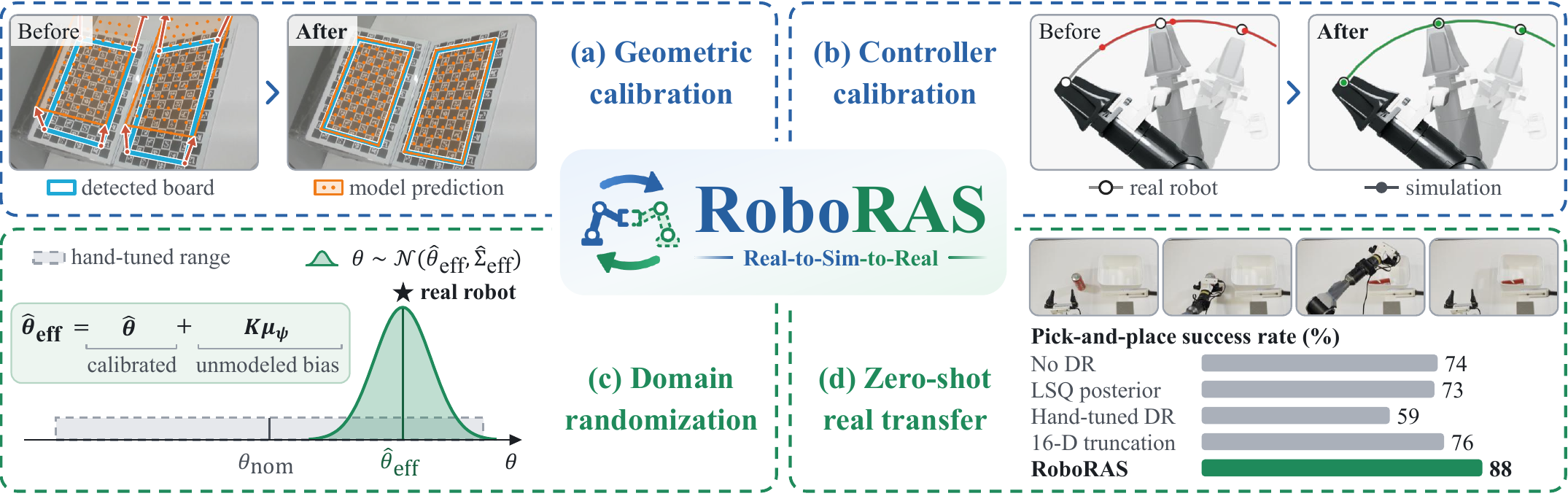}
\caption[Overview of RoboRAS real-to-sim-to-real results]{\textbf{Overview of RoboRAS real-to-sim-to-real results.}
\textbf{(a)}~Geometric calibration aligns predicted ChArUco corners with detections on a held-out view.
\textbf{(b)}~Controller calibration eliminates trajectory lag between simulation and hardware under identical commands.
\textbf{(c)}~SAEP replaces wide hand-tuned ranges with a calibrated posterior centered on the real robot.
\textbf{(d)}~Zero-shot real-world pick-and-place rollouts and success rates ($100$ trials per scheme).}
\label{fig:intro}
\end{minipage}
\par\vspace{3mm}

\begin{reportabstract}
Collecting real-world interaction data is expensive, limiting the scalability of robotic manipulation policies; synthesizing data at scale in simulation for zero-shot real-world transfer is a key path to overcoming this bottleneck. However, real robots and simulators suffer from simultaneous kinematic, sensing, and control mismatches, and existing work lacks an end-to-end Real-to-Sim-to-Real (R2S2R) pipeline connecting calibration with domain randomization (DR). To address this gap, we present \textbf{RoboRAS} (\emph{Robot Reality-Alignment System}), a unified cross-embodiment R2S2R calibration and posterior-driven DR system requiring no external metrology---relying solely on onboard sensors and low-cost calibration boards. In calibration, RoboRAS performs robust MAP estimation on a product manifold with second-moment covariance calibration to eliminate posterior collapse. In transfer, we introduce Sim-Admissible Equivalent Projection (SAEP) to optimally map the high-dimensional calibrated posterior onto simulator-tunable parameters, yielding a tuning-free joint DR distribution and theoretical bounds linking calibration error to real-world transfer success. Across dual-arm, wheeled-arm, and humanoid platforms, RoboRAS cuts reprojection error by up to $84\%$ over open-source tools, reduces closed-loop 3D tracking error by nearly an order of magnitude, and restores $90\%$ confidence coverage from $<2\%$ to $93.3\%$ overall. The resulting DR achieves $88\%$ zero-shot manipulation success, outperforming hand-tuned DR and other baselines.
\end{reportabstract}

\clearpage

\section{Introduction}\label{sec:introduction}
Physics simulation is becoming a primary data source for training robotic policies~\cite{tobin2017domain,peng2018sim}, yet direct sim-to-real transfer remains limited by coupled kinematic, sensing, and control mismatches. Currently, calibration yields only point estimates without trustworthy uncertainty, while domain randomization (DR) bounds are tuned empirically, leaving the two stages disconnected. 

This disconnect raises two fundamental questions in Real-to-Sim-to-Real (R2S2R) alignment: first, \emph{without external metrology, can coupled kinematic, sensing, and control parameters be calibrated across embodiments, and what error structure causes standard posteriors to collapse by orders of magnitude on real robots?} Second, \emph{is there a statistical first principle underlying DR bounds, determined by physical calibration itself? Once calibrated physical uncertainty is projected onto the simulator's limited tunable space, does it essentially define the theoretically optimal distribution for rollout-free sim-to-real DR?}

\begin{figure}[htbp]
  \centering
  \includegraphics[width=\linewidth]{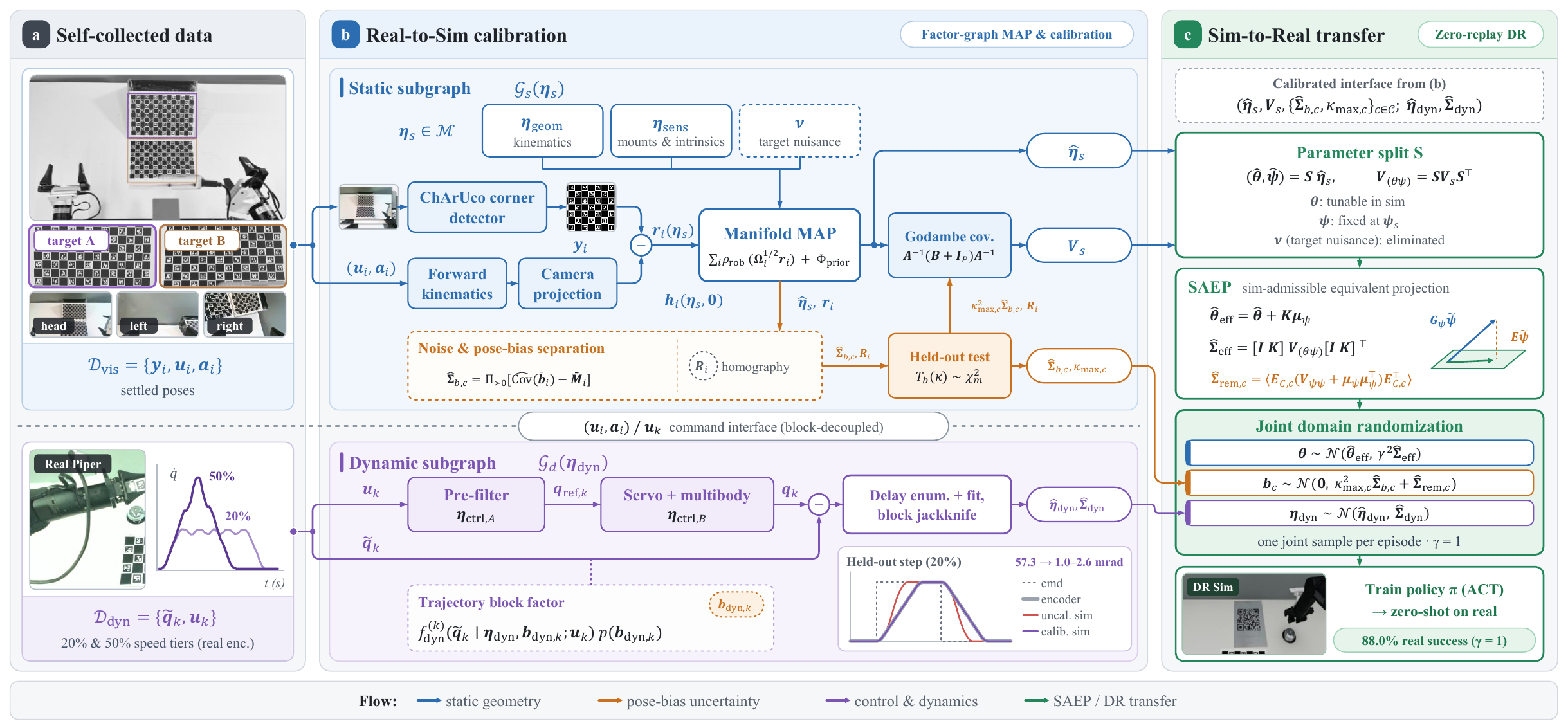}
  \caption{\textbf{Overview of RoboRAS.} \textbf{(a)}~Self-collected static board views and dynamic trajectories. \textbf{(b)}~Command-decoupled Real-to-Sim calibration via static manifold MAP with bias-separated Godambe/held-out uncertainty calibration and dynamic identification. \textbf{(c)}~SAEP maps the calibrated posterior onto simulator-tunable parameters for tuning-free joint DR and zero-shot transfer.}
  \label{fig:method}
\end{figure}

Motivated by these questions, we present \textbf{RoboRAS} (Fig.~\ref{fig:method}) and formulate three falsifiable hypotheses:
\begin{itemize}
    \item \textbf{H1 (Joint Calibration and Bias Separation):} For arbitrary tree-structured robots and multi-camera setups, partitioning a static--dynamic bipartite factor graph at the joint-command interface enables joint calibration of robot, camera, and control parameters; moreover, separating measurement noise from pose- and trajectory-level shared systematic biases through second-moment Godambe covariance calibration eliminates posterior collapse while maintaining high accuracy.
    \item \textbf{H2 (Tuning-Free Sim-to-Real DR):} Deriving a joint DR distribution directly from the calibrated posterior captures cross-parameter correlations without manual tuning or real-world rollouts; moreover, for unadjustable physical discrepancies in simulation, \emph{Sim-Admissible Equivalent Projection} (SAEP) maps them onto the tunable space while preserving compensation structure and folding non-mappable orthogonal residuals into camera-side randomization.
    \item \textbf{H3 (Theoretical Bounds Bridging Calibration and Transfer):} On the calibration side, the Cram\'er--Rao lower bound on prediction error and a second-moment analysis explain how unmodeled shared biases drive posterior collapse; on the transfer side, SAEP achieves workspace-weighted unique optimality, and held-out validation establishes a geometric lower bound on expected real-world success.
\end{itemize}

\section{Related Work}\label{sec:related_work}
\textbf{Hand-eye and kinematic calibration.} Hand-eye methods estimate camera extrinsics from paired motions~\cite{tsai1989handeye,park1994robot,horaud1995handeye,daniilidis1999handeye} or markerless differentiable rendering~\cite{chen2023easyhec}, assuming exact kinematics. Full-chain calibration jointly optimizes kinematics, compliance, and extrinsics~\cite{pradeep2014calibrating,li2022regularized,lu2026omnicalib,zha2026wholebody}, but relies on external metrology or yields only point estimates; prior uncertainty methods treat cameras~\cite{hagemann2022inferring}, hand-eye transforms~\cite{ulrich2024uncertainty}, or kinematic chains~\cite{gerstewitz2026calibration} in isolation rather than isolating pose-level biases within a unified full-chain model. RoboRAS jointly calibrates kinematics, cameras, and targets without external metrology and separates pose-level biases to yield held-out-validated covariances.

\textbf{Dynamics and controller calibration.} Rigid-body identification recovers physically consistent inertias~\cite{wensing2018linear} and extends to whole-body geometric--inertial estimation~\cite{nguyen2023figaroh}. Actuator and controller methods identify drive parameters via simulation~\cite{bjelonic2026pace}, learn neural actuator or residual models~\cite{he2025asap,dou2026neuralactuator}, or model command-shaping pre-filters~\cite{yang2026geniesim}. Unlike these point-estimate approaches decoupled from kinematics, we jointly identify the pre-filter and actuator dynamics with held-out calibrated uncertainty.

\textbf{Domain randomization from real data.} DR bridges the reality gap via randomized simulation~\cite{tobin2017domain,peng2018sim}, yet depends heavily on hand-tuned ranges~\cite{josifovski2022analysis}. Prior work reduces manual tuning by fitting DR distributions from real-world rollouts or trajectories~\cite{chebotar2019closing,ramos2019bayessim,tiboni2023dropo}, or combining system identification or real-to-sim reconstruction with empirical randomization~\cite{torne2024rialto,memmel2024asid}. RoboRAS derives both the DR mean and covariance directly from calibration, avoiding real-world policy rollouts and empirical bounds.

\section{Method}\label{sec:method}
\subsection{Real-to-Sim Calibration}
\label{sec:r2s}

We calibrate an arbitrary tree-structured robot with cameras $\mathcal{C}$ and planar boards from self-collected data $\mathcal{D} = \{\mathcal{D}_{\mathrm{vis}}, \mathcal{D}_{\mathrm{dyn}}\}$: static views $\mathcal{D}_{\mathrm{vis}} = \{\bm{y}_i, \bm{u}_i, \bm{a}_i\}_{i=1}^{n}$ with board-corner pixels $\bm{y}_i$, joint commands $\bm{u}_i \in \mathbb{R}^{n_q}$, and per-joint approach directions $\bm{a}_i \in \{-1,0,+1\}^{n_q}$, and excitation trajectories $\mathcal{D}_{\mathrm{dyn}} = \{\tilde{\bm{q}}_k, \bm{u}_k\}_{k=1}^{n_{\mathrm{tr}}}$ with encoder sequences $\tilde{\bm{q}}_k$ and command sequences $\bm{u}_k$.

\textbf{Parameter space.} The unknowns $\bm{\eta} = (\bm{\eta}_{\mathrm{s}}, \bm{\eta}_{\mathrm{dyn}})$ split into static and dynamic parts. The static parameters $\bm{\eta}_{\mathrm{s}} = (\bm{\eta}_{\mathrm{geom}}, \bm{\eta}_{\mathrm{sens}}, \bm{\nu})$ cover robot geometry $\bm{\eta}_{\mathrm{geom}}$ (base and joint-zero corrections, link tolerances, backlash, and gravitational compliance), camera sensing $\bm{\eta}_{\mathrm{sens}}$ (mean mounting poses, bracket deflection, and intrinsics), and calibration nuisances $\bm{\nu}$ (board poses and deformation, inter-session shifts, and fingertip-marker poses). The dynamic parameters $\bm{\eta}_{\mathrm{dyn}} = (\bm{\eta}_{\mathrm{ctrl,A}}, \bm{\eta}_{\mathrm{ctrl,B}})$ cover the command-shaping pre-filter $\bm{\eta}_{\mathrm{ctrl,A}}$ (including delay) and servo actuation $\bm{\eta}_{\mathrm{ctrl,B}}$ (including rotor inertia).
The parameters lie on the product manifold $\mathcal{M} = (S^1)^{n_a} \times SE(3)^{n_g} \times \mathbb{R}_{>0}^{n_+} \times \mathbb{R}^{n_{\mathrm{euc}}}$.

\textbf{Global MAP problem.} We solve the maximum a posteriori (MAP) problem $\hat{\bm{\eta}} = \arg\max_{\bm{\eta} \in \mathcal{M}} p(\bm{\eta} \mid \mathcal{D})$ and output a calibrated tangent-space error covariance defining the randomization domain in Section~\ref{sec:s2r}.{\emergencystretch=5em\par}

\textbf{Full joint probabilistic model.} With latent biases $\mathcal{X}_{\mathrm{lat}} \triangleq \big\{\{\bm{b}_i\}_{i=1}^{n},\, \{\bm{b}_{\mathrm{dyn},k}\}_{k=1}^{n_{\mathrm{tr}}}\big\}$, the posterior factorizes into priors, static visual factors, and dynamic trajectory factors:
\begin{equation}
\label{eq:r2s_factor}
\begin{aligned}
p\big(\bm{\eta}, \mathcal{X}_{\mathrm{lat}} \mid \mathcal{D}\big)
&\propto p(\bm{\eta}_{\mathrm{s}})\, p(\bm{\eta}_{\mathrm{dyn}}) \\
&\quad \cdot \prod_{i=1}^{n} f_{\mathrm{vis}}^{(i)}\big(\bm{y}_i \mid \bm{\eta}_{\mathrm{s}}, \bm{b}_i\big)\, p(\bm{b}_i) \\
&\quad \cdot \prod_{k=1}^{n_{\mathrm{tr}}} f_{\mathrm{dyn}}^{(k)}\big(\tilde{\bm{q}}_k \mid \bm{\eta}_{\mathrm{ctrl,A}}, \bm{\eta}_{\mathrm{ctrl,B}}, \\
&\qquad\qquad \bm{b}_{\mathrm{dyn},k};\, \bm{u}_k\big)\, p(\bm{b}_{\mathrm{dyn},k}),
\end{aligned}
\end{equation}

\textbf{Factor-graph partitioning and static--dynamic decoupling.} Following~\eqref{eq:r2s_factor}, we split the joint problem into a static subgraph $\mathcal{G}_{\mathrm{s}}$ (visual and pose-bias factors), outputting $(\hat{\bm{\eta}}_{\mathrm{s}}, \bm{V}_{\mathrm{s}})$ and per-camera $(\hat{\bm{\Sigma}}_{b,c}, \kappa_{\max,c})$, and a dynamic subgraph $\mathcal{G}_{\mathrm{d}}$ (trajectory factors), outputting $(\hat{\bm{\eta}}_{\mathrm{dyn}}, \hat{\bm{\Sigma}}_{\mathrm{dyn}})$. This decoupling holds because settled static images are insensitive to dynamics, joint-space trajectories are insensitive to camera and board parameters, and the sole shared steady-state joint offset is absorbed at the command interface by $\mathcal{G}_{\mathrm{s}}$ and removed via per-segment initial-state alignment in $\mathcal{G}_{\mathrm{d}}$, leaving the joint information matrix nearly block-diagonal.

\textbf{Estimation algorithm.} RoboRAS estimates the parameters in three steps:
\begin{enumerate}
    \item \textbf{Static manifold MAP (subgraph $\mathcal{G}_{\mathrm{s}}$):} Setting $\bm{b}_i = \bm{0}$ under working independence (deferring pose biases to covariance estimation) and defining $\bm{r}_i(\bm{\eta}_{\mathrm{s}}) = \bm{y}_i - \bm{h}_i(\bm{\eta}_{\mathrm{s}}, \bm{0})$, we solve
\begin{equation}
\label{eq:r2s_map_vis}
\hat{\bm{\eta}}_{\mathrm{s}} = \arg\min_{\bm{\eta}_{\mathrm{s}}} \sum_{i=1}^{n} \rho_{\mathrm{rob}}\!\big(\bm{\Omega}_i^{1/2}\bm{r}_i(\bm{\eta}_{\mathrm{s}})\big) + \Phi_{\mathrm{prior}}(\bm{\eta}_{\mathrm{s}}),
\end{equation}
where diagonal working weights $\bm{\Omega}_i \succ \bm{0}$ are inverse variances grouped by (camera, board), and $\rho_{\mathrm{rob}}$ is the squared loss (replaced by a Huber loss when corner misdetections occur). This objective is optimized iteratively via tangent-space retraction $\bm{\eta}_{\mathrm{s}} \leftarrow \bm{\eta}_{\mathrm{s}} \boxplus \Delta\bm{\eta}_{\mathrm{s}}$.
    \item \textbf{Separating pixel noise from pose bias:} The pixel-noise covariance $\bm{R}_i$ is estimated independently from per-board planar homography residuals. At $\hat{\bm{\eta}}_{\mathrm{s}}$, we compute the one-shot method-of-moments estimate $\hat{\bm{\Sigma}}_{b,c} = \Pi_{\succ 0}[\widehat{\mathrm{Cov}}(\bar{\bm{b}}_i) - \overline{\bm{M}_i}]$, where $\widehat{\mathrm{Cov}}$ and $\overline{\cdot}$ are taken over independent physical poses of camera $c$, $\bar{\bm{b}}_i$ is the least-squares rigid-body pose correction to the residuals of pose $i$, $\bm{M}_i$ is its single-view covariance induced by $\bm{R}_i$, and $\Pi_{\succ 0}$ projects onto the positive-definite cone.
    \item \textbf{Dynamic identification (subgraph $\mathcal{G}_{\mathrm{d}}$):} To resolve phase-lag aliasing between discrete time delay and rotor inertia, an outer loop enumerates integer control-cycle delays while an inner loop jointly optimizes the remaining continuous parameters in $\bm{\eta}_{\mathrm{ctrl,A}}$ and $\bm{\eta}_{\mathrm{ctrl,B}}$ over a log-bounded domain to minimize simulated trajectory residuals. We then estimate $\hat{\bm{\Sigma}}_{\mathrm{dyn}}$ via block jackknife across independent trajectory segments.
\end{enumerate}

\textbf{Uncertainty quantification.} We adopt three assumptions: (A1)~$\bm{b}_i$ is shared within each pose and independent across distinct physical poses and of $\bm{\epsilon}_i$; both are zero-mean with finite covariances $\bm{\Sigma}_{b,c_i}$ and $\bm{R}_i$. (A2)~The true parameter satisfies $\mathbb{E}[\bm{\eta}_{\mathrm{s}}^\star \boxminus \bm{\eta}_{\mathrm{s},0}] = \bm{0}$ and $\mathrm{Cov}(\bm{\eta}_{\mathrm{s}}^\star \boxminus \bm{\eta}_{\mathrm{s},0}) = \bm{I}_{\mathrm{P}}^{-1}$, where $\bm{\eta}_{\mathrm{s},0}$ is the prior mean and $\bm{I}_{\mathrm{P}} = \nabla^2_{\boxplus}\Phi_{\mathrm{prior}}(\hat{\bm{\eta}}_{\mathrm{s}})$ is the prior information matrix. (A3)~A first-order expansion of $\bm{h}_i$ in $(\bm{\eta}_{\mathrm{s}}, \bm{b}_i)$ holds near $\hat{\bm{\eta}}_{\mathrm{s}}$, with Jacobians $\bm{J}_i = \partial \bm{h}_i / \partial \bm{\eta}_{\mathrm{s}}$ and $\bm{X}_i = \partial \bm{h}_i / \partial \bm{b}_i$.

\begin{proposition}[Prediction Covariance]
\label{prop:r2s_pred}
Under Assumptions A1--A3, for any working weights $\bm{\Omega}_i \succ \bm{0}$, the pose prediction error of~\eqref{eq:r2s_map_vis} for camera $c$ at an unseen command $\bm{u}$ has covariance $\bm{P}_c(\bm{u}) = \bm{G}_c(\bm{u})\bm{V}_{\mathrm{s}}\bm{G}_c(\bm{u})^\top + \bm{\Sigma}_{b,c}$, where $\bm{G}_c(\bm{u})$ is the Jacobian of camera $c$'s pose with respect to $\bm{\eta}_{\mathrm{s}}$. Under squared loss, the second-moment Godambe covariance is
\begin{equation}
\label{eq:r2s_godambe}
\begin{aligned}
\bm{V}_{\mathrm{s}} &= \bm{A}^{-1}\big(\bm{B} + \bm{I}_{\mathrm{P}}\big)\bm{A}^{-1}, \\
\bm{A} &= \textstyle\sum_{i=1}^{n} \bm{J}_i^\top \bm{\Omega}_i \bm{J}_i + \bm{I}_{\mathrm{P}}, \\
\bm{B} &= \textstyle\sum_{i=1}^{n} \bm{J}_i^\top \bm{\Omega}_i \big(\bm{R}_i + \bm{X}_i \bm{\Sigma}_{b,c_i} \bm{X}_i^\top\big)\bm{\Omega}_i \bm{J}_i.
\end{aligned}
\end{equation}
\end{proposition}

\textbf{Cram\'er--Rao lower bound (CRB).} In the bias-free setting, the data Fisher information $\bm{I}_{\mathrm{D}} = \sum_{i=1}^{n} \bm{J}_i^\top \bm{R}_i^{-1} \bm{J}_i$ and total information $\bm{I}_{\eta} = \bm{I}_{\mathrm{D}} + \bm{I}_{\mathrm{P}}$ give $\mathrm{Cov}(\hat{\bm{\eta}}_{\mathrm{s}} \boxminus \bm{\eta}_{\mathrm{s}}^\star) \succeq \bm{I}_{\eta}^{-1}$ and the camera-$c$ pose bound $\mathrm{CRB}_c(\bm{u}) = \bm{G}_c(\bm{u})\,\bm{I}_{\eta}^{-1}\,\bm{G}_c(\bm{u})^\top$, which $\bm{I}_{\mathrm{P}}$ anchors along directions unobservable from images.

\begin{corollary}[Posterior Underestimation]
\label{cor:r2s_under}
When $\bm{\Omega}_i = \bm{R}_i^{-1}$, $\bm{A} = \bm{I}_{\eta}$ and~\eqref{eq:r2s_godambe} reduces to $\bm{V}_{\mathrm{s}} = \bm{I}_{\eta}^{-1} + \bm{I}_{\eta}^{-1}\bm{D}\bm{I}_{\eta}^{-1}$ with $\bm{D} = \sum_{i=1}^{n} \bm{J}_i^\top \bm{R}_i^{-1}\bm{X}_i \bm{\Sigma}_{b,c_i} \bm{X}_i^\top \bm{R}_i^{-1} \bm{J}_i \succeq \bm{0}$; the standard independent-noise posterior $\bm{I}_{\eta}^{-1}$ omits the second term and thus systematically underestimates uncertainty.
\end{corollary}

This explains posterior collapse: $\bm{I}_{\eta}^{-1}$ shrinks with the total number of corners (tens of thousands), whereas $\bm{I}_{\eta}^{-1}\bm{D}\bm{I}_{\eta}^{-1}$ shrinks only with the number of independent physical poses (tens).

\textbf{Held-out scale test.} Since $\hat{\bm{\Sigma}}_{b,c}$ is fitted on calibration poses, we validate its scale on $n_{\mathrm{val}}$ independent held-out poses of camera $c$. Let $\hat{\bm{e}}_i \in \mathbb{R}^6$ be the residual between the corner-fitted and predicted poses, $\bm{M}_i$ its single-view covariance, and $\bm{G}_i \triangleq \bm{G}_c(\bm{u}_i)$. Modeling the true pose-bias covariance as $\kappa^2\hat{\bm{\Sigma}}_{b,c}$ and projecting out the shared parameter error $\bm{\Delta}$ gives the scale test statistic
\begin{equation}
\label{eq:r2s_kappamax}
T_b(\kappa) = \min_{\bm{\Delta}} \textstyle\sum_{i=1}^{n_{\mathrm{val}}} \big\|\hat{\bm{e}}_i - \bm{G}_i\bm{\Delta}\big\|^2_{(\kappa^2 \hat{\bm{\Sigma}}_{b,c} + \bm{M}_i)^{-1}}.
\end{equation}

\begin{proposition}[Distribution of the Scale Test Statistic]
\label{prop:r2s_scale}
Under Assumptions A1, A3, and a local Gaussian working assumption treating $\hat{\bm{\Sigma}}_{b,c}$ and $\bm{M}_i$ as known, if the true pose-bias covariance is $\kappa^2 \hat{\bm{\Sigma}}_{b,c}$, then $T_b(\kappa) \sim \chi^2_m$ with $m = 6 n_{\mathrm{val}} - \mathrm{rank}(\bm{G}_{\mathrm{val}})$, where $\bm{G}_{\mathrm{val}}$ stacks all $\bm{G}_i$. The statistic is invariant to $\bm{\Delta}$ and strictly decreasing in $\kappa$.
\end{proposition}

For camera $c$, let $\hat{\kappa}_{\mathrm{hi},c}$ solve $T_b(\kappa) = \chi^2_{m,\,0.05}$ and set $\kappa_{\max,c} = \max(1, \hat{\kappa}_{\mathrm{hi},c})$ as the $95\%$ upper confidence bound on the pose-bias scale. Substituting $\kappa_{\max,c}^2\hat{\bm{\Sigma}}_{b,c}$ into~\eqref{eq:r2s_godambe} yields the calibrated covariance $\bm{V}_{\mathrm{s}}$.

\begin{table}[t]
\centering
\caption{Cross-embodiment calibration accuracy. Wrist and Head report held-out camera reprojection RMS (px); Flange denotes 3D position error (mm). Bold marks the best per column.}
\label{tab:r2s_baselines}
\footnotesize
\setlength{\tabcolsep}{4pt}
\begin{tabular*}{\linewidth}{@{\extracolsep{\fill}}lrrrrrrrrr@{}}
\toprule
 & \multicolumn{3}{c}{Dual-Arm Piper} & \multicolumn{3}{c}{Wheeled-Arm Luna} & \multicolumn{3}{c}{Humanoid RP1} \\
\cmidrule(lr){2-4} \cmidrule(lr){5-7} \cmidrule(l){8-10}
Method & Wrist & Head & Flange & Wrist & Head & Flange & Wrist & Head & Flange \\
\midrule
\multicolumn{10}{@{}l}{\scriptsize\textit{Existing calibration tools and joint baselines}} \\
OpenCV hand-eye~\cite{tsai1989handeye,park1994robot,horaud1995handeye,daniilidis1999handeye} & $12.91$ & $15.32$ & $14.52$ & $17.28$ & $0.79$ & $46.53$ & $58.22$ & $242.68$ & $13.07$ \\
ETH hand-eye toolbox~\cite{furrer2017evaluation} & $15.92$ & $14.17$ & $18.03$ & $20.25$ & $1.12$ & $46.19$ & $28.24$ & $33.00$ & $14.43$ \\
Industrial Calibration & $12.61$ & $11.40$ & $12.61$ & $5.29$ & $0.41$ & $31.72$ & $11.18$ & $2.23$ & $11.70$ \\
Probabilistic $AX = YB$~\cite{ha2023probabilistic} & $13.48$ & $14.55$ & $14.19$ & $16.03$ & $0.77$ & $50.93$ & $45.93$ & $230.59$ & $12.33$ \\
Excalibur~\cite{horn2021online} & $13.45$ & $14.51$ & $14.71$ & $13.98$ & $0.76$ & $52.53$ & $25.26$ & $90.47$ & $13.52$ \\
Certifiable RWHEC~\cite{wise2026certifiably} & $13.24$ & $14.80$ & $14.76$ & $17.01$ & $0.80$ & $54.02$ & $48.59$ & $221.18$ & $13.42$ \\
Two-step (camera, then kinematics) & $18.76$ & $13.57$ & $13.24$ & $10.32$ & $0.57$ & $20.45$ & $9.82$ & $2.23$ & $10.85$ \\
\texttt{robot\_calibration} & $6.46$ & $17.72$ & $16.45$ & $4.54$ & $0.46$ & $38.37$ & $9.32$ & $2.51$ & $6.92$ \\
FIGAROH~\cite{nguyen2023figaroh} & $6.72$ & $11.11$ & $14.14$ & $14.26$ & $0.63$ & $77.92$ & $8.25$ & $2.14$ & $10.56$ \\
Conventional joint least squares & $5.35$ & $7.01$ & $9.99$ & $1.02$ & $0.33$ & $15.73$ & $8.73$ & $2.49$ & $\mathbf{6.38}$ \\
\midrule
\multicolumn{10}{@{}l}{\scriptsize\textit{Statistical estimators under the identical forward model}} \\
Config-dependent kinematics~\cite{lu2025configuration} & $10.07$ & $12.74$ & $11.18$ & $\mathbf{0.71}$ & $\mathbf{0.25}$ & $9.23$ & $12.75$ & $2.63$ & $8.43$ \\
Alternating BA & $6.02$ & $8.50$ & $11.63$ & $2.19$ & $0.83$ & $11.71$ & $7.65$ & $\mathbf{2.01}$ & $7.29$ \\
Tikhonov~\cite{li2022regularized} & $5.28$ & $6.60$ & $6.57$ & $1.16$ & $1.61$ & $\mathbf{8.02}$ & $7.69$ & $2.49$ & $7.81$ \\
Empirical Bayes~\cite{zha2026wholebody} & $5.03$ & $6.77$ & $6.02$ & $0.72$ & $\mathbf{0.25}$ & $9.02$ & $7.56$ & $2.39$ & $7.82$ \\
\midrule
\textbf{RoboRAS (Ours)} & $\mathbf{4.73}$ & $\mathbf{6.58}$ & $\mathbf{5.93}$ & $0.72$ & $\mathbf{0.25}$ & $8.28$ & $\mathbf{7.53}$ & $2.36$ & $6.87$ \\
\bottomrule
\end{tabular*}
\end{table}

\subsection{Domain Randomization from Calibration Uncertainty}
\label{sec:s2r}

\textbf{Parameter partitioning.} We split $\bm{\eta}_{\mathrm{s}}$ into simulator-tunable parameters $\bm{\theta} \in \mathbb{R}^{d}$ (base, joint-zero, and mean camera-mount corrections), remaining hardware parameters $\bm{\psi} \in \mathbb{R}^{d_\psi}$ held fixed at $\bm{\psi}_{\mathrm{s}}$ in simulation, and calibration nuisances $\bm{\nu}$. Linear selection $(\hat{\bm{\theta}}, \hat{\bm{\psi}}) = \bm{S}\hat{\bm{\eta}}_{\mathrm{s}}$ eliminates $\bm{\nu}$ with covariance $\bm{V}_{(\theta\psi)} = \bm{S}\bm{V}_{\mathrm{s}}\bm{S}^\top$. Let $\tilde{\bm{\psi}} = \bm{\psi}^\star - \bm{\psi}_{\mathrm{s}}$ and $\bm{\mu}_\psi = \hat{\bm{\psi}} - \bm{\psi}_{\mathrm{s}}$.

\textbf{Joint pose error and deployment assumption.} Stacking the 6-DoF right-perturbation real-to-sim pose errors of the end-effector frames ($\mathcal{F}$, $n_F$) and cameras ($\mathcal{C}$, $n_C$) yields a $6(n_F+n_C)$-D error vector. On hardware, each camera $c$ incurs an additional bias $\bm{b}_c \in \mathbb{R}^6$; we assume deployment shares the calibration workspace and camera-bias distribution independently of calibration data.

\textbf{Sim-Admissible Equivalent Projection (SAEP).} Because a simulator adjusts only $\bm{\theta}$ while real-to-sim error arises jointly from $(\bm{\theta}^\star, \bm{\psi}^\star)$, SAEP folds the $\bm{\theta}$-reproducible part of $\tilde{\bm{\psi}}$ into $\bm{\theta}$ and absorbs the orthogonal remainder into camera bias. With joint-pose Jacobians $\bm{G}_\theta(\bm{u}) \in \mathbb{R}^{6(n_F+n_C)\times d}$ and $\bm{G}_\psi(\bm{u},\bm{a}) \in \mathbb{R}^{6(n_F+n_C)\times d_\psi}$ at $(\hat{\bm{\theta}}, \bm{\psi}_{\mathrm{s}})$, the first-order parameter-induced pose error (excluding $\bm{b}_c$) is $\bm{\zeta}(\bm{u},\bm{a};\bm{\theta}) = \bm{G}_\theta(\bm{u})(\bm{\theta}^\star - \bm{\theta}) + \bm{G}_\psi(\bm{u},\bm{a})\tilde{\bm{\psi}}$. Over paired forward--reverse workspace samples $(\bm{u},\bm{a})$ (average $\langle\cdot\rangle$), choosing a block-diagonal weight $\bm{W} \succ \bm{0}$ with $\bm{H}_\theta = \langle \bm{G}_\theta^\top \bm{W}\bm{G}_\theta \rangle \succ \bm{0}$ and solving $\min_{\Delta\bm{\theta}}\langle \|\bm{G}_\psi\tilde{\bm{\psi}} - \bm{G}_\theta\Delta\bm{\theta}\|_{\bm{W}}^2 \rangle$ gives $\Delta\bm{\theta} = \bm{K}\tilde{\bm{\psi}}$, where (suppressing $(\bm{u},\bm{a})$)
\begin{equation}
\label{eq:s2r_K}
\bm{K} = \bm{H}_\theta^{-1}\langle \bm{G}_\theta^\top \bm{W}\bm{G}_\psi \rangle, \qquad
\bm{E} = \bm{G}_\psi - \bm{G}_\theta\bm{K}.
\end{equation}
Folding $\bm{K}\tilde{\bm{\psi}}$ into $\bm{\theta}$ yields the equivalent parameter, estimate, and covariance:
\begin{equation}
\label{eq:s2r_eff}
\begin{aligned}
\bm{\theta}_{\mathrm{eff}}^\star &= \bm{\theta}^\star + \bm{K}\tilde{\bm{\psi}}, \qquad
\hat{\bm{\theta}}_{\mathrm{eff}} = \hat{\bm{\theta}} + \bm{K}\bm{\mu}_\psi, \\
\hat{\bm{\Sigma}}_{\mathrm{eff}} &= \begin{bmatrix} \bm{I} & \bm{K} \end{bmatrix} \bm{V}_{(\theta\psi)} \begin{bmatrix} \bm{I} & \bm{K} \end{bmatrix}^\top.
\end{aligned}
\end{equation}
For each camera $c \in \mathcal{C}$, the unmappable camera residual has second moment $\hat{\bm{\Sigma}}_{\mathrm{rem},c} = \langle \bm{E}_{\mathrm{C},c}(\bm{V}_{\psi\psi} + \bm{\mu}_\psi\bm{\mu}_\psi^\top)\bm{E}_{\mathrm{C},c}^\top \rangle$ ($\bm{E}_{\mathrm{C},c}$ extracts the six rows of $\bm{E}$ for camera $c$) and is injected via extrinsic perturbation $\bm{b}_c$. By contrast, the remaining orthogonal end-effector residual $\bm{E}_{\mathrm{F}}\tilde{\bm{\psi}}$ cannot be injected independently of rigid-body kinematics in simulation and is instead accounted for in the sim-to-real residual $\bar{\varepsilon}_{\mathrm{res}}$ of Theorem~\ref{thm:transfer}.

\begin{proposition}[SAEP Orthogonal Decomposition]
\label{prop:eff}
To first order, for any $(\bm{\theta}^\star, \bm{\psi}^\star)$ and simulator parameter $\bm{\theta}$,
\begin{equation}
\label{eq:s2r_decomp}
\langle \|\bm{\zeta}(\bm{\theta})\|_{\bm{W}}^2 \rangle
= \|\bm{\theta}_{\mathrm{eff}}^\star - \bm{\theta}\|_{\bm{H}_\theta}^2 + \langle \|\bm{E}\tilde{\bm{\psi}}\|_{\bm{W}}^2 \rangle.
\end{equation}
\end{proposition}

By the normal equations $\langle \bm{G}_\theta^\top \bm{W}\bm{E} \rangle = \bm{0}$, $\bm{\theta} = \bm{\theta}_{\mathrm{eff}}^\star$ uniquely minimizes the workspace-weighted pose error. Moreover, under symmetric forward--reverse sampling, $\langle \bm{E}_{\mathrm{C},c} \rangle = \bm{0}$ and all backlash remains in the residual, folding directly into zero-mean camera bias $\bm{b}_c$; by contrast, direct truncation to $(\hat{\bm{\theta}}, \bm{V}_{\theta\theta})$ incurs nominal bias $\|\bm{K}\bm{\mu}_\psi\|_{\bm{H}_\theta}^2$ and discards cross-covariance cancellation between $\hat{\bm{\theta}}$ and $\hat{\bm{\psi}}$.

\textbf{Randomization domain.} Using the calibrated means and second-moment covariances under a Gaussian working distribution, folding camera-side residuals into $\bm{b}_c$, and incorporating the dynamic parameters $\bm{\eta}_{\mathrm{dyn}}$ identified in Section~\ref{sec:r2s} (point estimate $\hat{\bm{\eta}}_{\mathrm{dyn}}$, covariance $\hat{\bm{\Sigma}}_{\mathrm{dyn}}$) yields
\begin{equation}
\label{eq:s2r_domain}
\begin{aligned}
\bm{\theta} &\sim \mathcal{N}\big(\hat{\bm{\theta}}_{\mathrm{eff}},\, \gamma^2\hat{\bm{\Sigma}}_{\mathrm{eff}}\big), \\
\bm{b}_c &\sim \mathcal{N}\big(\bm{0},\, \kappa_{\max,c}^2\hat{\bm{\Sigma}}_{b,c} + \hat{\bm{\Sigma}}_{\mathrm{rem},c}\big), \quad c \in \mathcal{C}, \\
\bm{\eta}_{\mathrm{dyn}} &\sim \mathcal{N}\big(\hat{\bm{\eta}}_{\mathrm{dyn}},\, \hat{\bm{\Sigma}}_{\mathrm{dyn}}\big),
\end{aligned}
\end{equation}
where $\gamma > 0$ scales the domain. One joint sample is held fixed per episode, with positive dynamic parameters sampled in log space and delays rounded to simulation steps.

\textbf{Scaling factor and real-world success bound.} Let $p_\gamma$ be the distribution of $\bm{\theta}$ in~\eqref{eq:s2r_domain}, $s(\bm{\theta};\pi)$ the simulation success rate, and $S_{\mathrm{LCB}}(\gamma)$ the one-sided $1-\alpha_{\mathrm{CP}}$ Clopper--Pearson lower bound on $S(p_\gamma;\pi) = \mathbb{E}_{p_\gamma}[s(\bm{\theta};\pi)]$ from $N$ episodes. Assume \textbf{(C1)}~$\bm{\theta}_{\mathrm{eff}}^\star \sim q = \mathcal{N}(\hat{\bm{\theta}}_{\mathrm{eff}}, \bm{\Sigma})$ with $\bm{\Sigma} \preceq \bar{\kappa}^2\hat{\bm{\Sigma}}_{\mathrm{eff}}$ at confidence $1-\alpha_{\mathrm{cal}}$ ($\bar{\kappa}=1$ after held-out calibration), and \textbf{(C2)}~the symmetrized success rate around $\hat{\bm{\theta}}_{\mathrm{eff}}$ is quasiconcave. Let $\bar{\varepsilon}_{\mathrm{res}} = \mathbb{E}_{q}[s(\bm{\theta};\pi) - s_{\mathrm{real}}(\bm{\theta};\pi)]$ capture all unmodeled sim-to-real residuals (including $\bm{E}_{\mathrm{F}}\tilde{\bm{\psi}}$ and non-geometric gaps) and $F_d$ be the $\chi^2_d$ CDF.

\begin{theorem}[Real-World Transfer Bound]
\label{thm:transfer}
Under C1 and C2, for any fixed policy $\pi$ and scale $\gamma$, with joint probability at least $1 - \alpha_{\mathrm{cal}} - \alpha_{\mathrm{CP}}$, $\mathbb{E}_{q}[s_{\mathrm{real}}(\bm{\theta}_{\mathrm{eff}}^\star;\pi)] \ge S_{\mathrm{LB}}^{\mathrm{geom}}(\gamma) - \bar{\varepsilon}_{\mathrm{res}}$, where
\begin{equation}
\label{eq:s2r_lb}
S_{\mathrm{LB}}^{\mathrm{geom}}(\gamma) \triangleq
\begin{cases}
S_{\mathrm{LCB}}(\gamma), & \gamma \ge \bar{\kappa}, \\
F_d\!\big((\gamma/\bar{\kappa})^2 F_d^{-1}(S_{\mathrm{LCB}}(\gamma))\big), & \gamma < \bar{\kappa}.
\end{cases}
\end{equation}
Because $S(p_\gamma;\pi)$ is non-increasing in $\gamma$ while the shift vanishes for $\gamma \ge \bar{\kappa}$, the bound is tightest at $\gamma = \bar{\kappa}$.
\end{theorem}

Thus we set $\gamma = \bar{\kappa} = 1$, whereas the collapsed posterior $\bm{I}_{\eta}^{-1}$ (Corollary~\ref{cor:r2s_under}) yields $\gamma/\bar{\kappa} \ll 1$, causing $S_{\mathrm{LB}}^{\mathrm{geom}}$ to vanish in high dimensions.

\section{Experiments}\label{sec:experiments}
Experiments span three platforms: the dual-arm AgileX Piper, the tri-camera wheeled-arm Luna, and the humanoid RP1, with zero-shot sim-to-real transfer evaluated using an ACT policy~\cite{zhao2023learning} on real-world \texttt{pick and place} on Piper.

\subsection{Calibration and Uncertainty}
\label{sec:exp_r2s}

\textbf{Cross-embodiment static and dynamic calibration (H1).} Table~\ref{tab:r2s_baselines} shows that RoboRAS reduces visual reprojection error by $27\%$--$84\%$ over open-source tools on Piper and Luna and outperforms all external tools in 3D flange accuracy across all three embodiments; under the identical forward model, it achieves the lowest flange error on Piper and RP1 while remaining competitive on Luna. On dynamic trajectories, $\mathcal{G}_{\mathrm{d}}$ lowers joint tracking error to $1.0$--$2.6$~mrad across platforms ($1.03$~mrad on RP1 vs.\ $57.3$--$263.6$~mrad for nominal and recent actuator/controller baselines~\cite{he2025asap,bjelonic2026pace,dou2026neuralactuator,ruan2026x2real,yang2026geniesim}) and cuts closed-loop 3D flange error by nearly an order of magnitude ($68.52 \to 7.34$~mm).


\textbf{Eliminating posterior collapse (H1 and H3).} Table~\ref{tab:r2s_uncertainty} directly confirms \textbf{H1} and Corollary~\ref{cor:r2s_under}: independent-noise posteriors collapse severely ($<2\%$ coverage, up to $105\times$ underestimation), whereas separating shared biases with held-out scale calibration (Proposition~\ref{prop:r2s_scale}) restores $90\%$ confidence coverage to $93.3\%$ overall with calibration ratios near $1$ across all four held-out sets.

\begin{table}[htbp]
\centering
\caption{Held-out $90\%$ confidence coverage (Cov.) and error-to-std.\ ratio (Ratio; $1$ is ideal).}
\label{tab:r2s_uncertainty}
\footnotesize
\setlength{\tabcolsep}{3pt}
\begin{tabular*}{\linewidth}{@{\extracolsep{\fill}}lcccc@{}}
\toprule
 & \multicolumn{2}{c}{Indep.-Noise Post.} & \multicolumn{2}{c}{RoboRAS (Prop.~\ref{prop:r2s_pred})} \\
\cmidrule(lr){2-3} \cmidrule(l){4-5}
Platform (Samples) & Cov. & Ratio & Cov. & Ratio \\
\midrule
Piper $10$ arms ($137$) & $0.0\%$ & $104.9$ & $91.2\%$ & $1.01$ \\
Luna ($59$ views) & $1.7\%$ & $5.18$ & $98.3\%$ & $0.78$ \\
RP1, camera ($33$) & $0.0\%$ & $18.4$ & $97.0\%$ & $0.92$ \\
RP1, dynamics ($24$) & $0.0\%$ & $15.03$ & $87.5\%$ & $1.16$ \\
\bottomrule
\end{tabular*}
\end{table}

\subsection{SAEP and Zero-Shot Transfer}
\label{sec:exp_s2r}

\textbf{Equivalent projection optimality (H2 and H3).} Table~\ref{tab:s2r_fold} confirms Proposition~\ref{prop:eff}: across all platforms, SAEP captures up to $95.2\%$ of workspace variance and cuts orientation mismatch by $62\%$--$79\%$ over direct truncation, confirming that equivalent projection substantially outperforms direct truncation when reducing to simulator-tunable parameters.

\begin{table}[htbp]
\centering
\caption{Workspace geometric mismatch after reduction to simulator-tunable parameters (mm / mrad).}
\label{tab:s2r_fold}
\footnotesize
\setlength{\tabcolsep}{3pt}
\begin{tabular*}{\linewidth}{@{\extracolsep{\fill}}lccc@{}}
\toprule
Platform (Dim.) & Var.\ Capt. & Direct Trunc. & SAEP (Ours) \\
\midrule
Piper left ($73 \to 16$) & $70.5\%$ & $5.01$ / $12.31$ & $\mathbf{2.48}$ / $\mathbf{4.70}$ \\
Piper right ($73 \to 16$) & $62.5\%$ & $4.71$ / $20.46$ & $\mathbf{4.11}$ / $\mathbf{6.75}$ \\
Luna ($213 \to 52$) & $70.8\%$ & $6.62$ / $36.79$ & $\mathbf{4.95}$ / $\mathbf{7.88}$ \\
RP1 ($140 \to 22$) & $95.2\%$ & $13.72$ / $39.33$ & $\mathbf{5.42}$ / $\mathbf{11.25}$ \\
\bottomrule
\end{tabular*}
\end{table}

\textbf{Zero-shot real-world transfer (H2 and H3).} Fig.~\ref{fig:intro}(d) evaluates real-world \texttt{pick and place} over $100$ trials per scheme. Hand-tuned DR degrades performance below no randomization, while the collapsed posterior ($\bm{I}_{\eta}^{-1}$) behaves virtually identically to no randomization, consistent with Theorem~\ref{thm:transfer}. Direct truncation yields only marginal gain, whereas RoboRAS (SAEP, $\gamma=1$) reaches $88\%$ success without manual tuning, confirming that both calibrated uncertainty and equivalent projection drive zero-shot transfer.


\section{Conclusion}\label{sec:conclusion}
This work shows that Real-to-Sim calibration and Sim-to-Real domain randomization need not be treated as two disconnected heuristic pipelines. Real-robot calibration residuals are dominated by pose- and trajectory-level shared systematic biases rather than independent sensor noise; separating these biases and applying second-moment calibration eliminates posterior collapse at its source. Projected onto the simulator's tunable space via SAEP, the calibrated posterior directly drives effective joint domain randomization with zero real-world rollouts and no manual tuning, while providing a theoretical basis for isolating non-geometric transfer residuals.

\section{Future Work}\label{sec:limitations}
To further validate \textbf{H1}--\textbf{H3} in the next stage, we will conduct three concrete studies: (1)~running a multi-scale $\gamma$-sweep on real-world rollouts to compare empirical success against the lower bound in Theorem~\ref{thm:transfer} (directly testing the $\gamma=1$ optimum), alongside dynamic-calibration/DR ablations and an additional tighter-tolerance manipulation task; (2)~performing pose-count subsampling on our single-run autonomous dataset ($\sim$2~hours unattended) to determine the minimum number of independent poses needed for converged accuracy and $90\%$ coverage (Corollary~\ref{cor:r2s_under}), while reporting full end-to-end runtime; and (3)~evaluating multi-quantile coverage ($50\%$--$95\%$) and nonlinear versus first-order SAEP residuals on held-out hardware data to empirically bound our Gaussian and local-linearization assumptions.


\renewcommand{\refname}{References}
\phantomsection
\addcontentsline{toc}{section}{References}

\bibliographystyle{plainnat}
\bibliography{references}

\clearpage
\section*{Author List}
\phantomsection
\addcontentsline{toc}{section}{Author List}
\begingroup
\setlength{\columnsep}{12mm}
\begin{multicols}{2}
\raggedcolumns
\textbf{Equal Contribution}
\begin{itemize}[leftmargin=0pt]
    \item[] Zengxiang Huang
    \item[] Zhexiong Wang
\end{itemize}

\medskip
\textbf{Corresponding Authors}
\begin{itemize}[leftmargin=0pt]
    \item[] Haifeng Zhang
    \item[] Qiaozhi Wang
\end{itemize}

\columnbreak
\textbf{Contributors}
\begin{itemize}[leftmargin=0pt]
    \item[] Zhengyi Fang
    \item[] Yuchen Bian
    \item[] Hanbing Zhang
    \item[] Qimai Yan
    \item[] Guangxin Yang
    \item[] Junhan Sun
    \item[] Shengze Xu
    \item[] Jianjie Chen
    \item[] Haoyang Luo
    \item[] Qihang Chen
    \item[] Rui Song
    \item[] Mingzhe Liu
\end{itemize}
\end{multicols}
\endgroup

\end{document}